\documentclass[10pt,twocolumn,letterpaper]{article}

\usepackage[pagenumbers]{cvpr}

\usepackage{multirow}
\usepackage{longtable}
\usepackage{array}
\usepackage{tabularx}
\usepackage{colortbl}
\usepackage[normalem]{ulem}
\usepackage{tikz}
\usepackage{pifont}

\definecolor{req1bg}{HTML}{24599A}
\definecolor{req1fg}{HTML}{FFFFFF}
\definecolor{req2bg}{HTML}{1F6F5C}
\definecolor{req2fg}{HTML}{FFFFFF}
\definecolor{req3bg}{HTML}{A9462E}
\definecolor{req3fg}{HTML}{FFFFFF}
\newcommand{\requirementtag}[1]{%
  \smash{\tikz[baseline=(requirement.base)]{%
    \node[circle, minimum size=13pt, outer sep=0pt, inner sep=0pt,
          fill=req#1bg, text=req#1fg] (requirement)
          {\fontsize{7.5}{10}\selectfont\bfseries R#1};%
  }}%
}

\definecolor{cvprblue}{rgb}{0.21,0.49,0.74}
\definecolor{codepink}{HTML}{E6007E}
\usepackage[pagebackref,breaklinks,colorlinks,allcolors=cvprblue]{hyperref}
\newcommand{\hnuemail}[1]{\href{mailto:#1@hnu.edu.cn}{\textcolor{black}{\nolinkurl{#1}}}}
\usepackage{comment}

\title{Associate, Match, and Propagate: Full-Spectrum Guidance for Training-free Zero-Shot Hyperspectral Classification}

\author{%
  Zhiyu Wang\qquad Wang Liu\qquad Puhong Duan\qquad Bin Sun\qquad Xudong Kang\qquad Shutao Li\\[3pt]
  School of Artificial Intelligence and Robotics, Hunan University, China\\
  {\footnotesize\usefont{T1}{lmtt}{m}{n}\urlstyle{same}%
    \{\hnuemail{zhiyuwang}, \hnuemail{liuwa}, \hnuemail{puhong_duan},
    \hnuemail{sunbin611}, \hnuemail{xudong_kang}, \hnuemail{shutao_li}\}@hnu.edu.cn%
    \quad\hypersetup{urlcolor=codepink}\url{https://github.com/wangzhiyu918/AMP}%
  }%
}
\hypersetup{%
  pdftitle={\thetitle},
  pdfauthor={Zhiyu Wang, Wang Liu, Puhong Duan, Bin Sun, Xudong Kang, Shutao Li}
}

\begin{document}
\maketitle
\begin{abstract}
Zero-shot hyperspectral image classification aims to recognize land-cover categories without labeled training examples.  Vision--language models (VLMs) provide transferable semantic knowledge, but their predictions on RGB proxies do not directly exploit the full spectral measurements. We present Associate, Match, and Propagate (AMP), a training-free framework that incorporates full-spectrum information into frozen VLM inference. Associate constructs class-agnostic spectral prototypes and models pixel--prototype and prototype--prototype associations. Match then projects these associations onto visual patches to modulate CLIP attention, producing spectrally guided semantic predictions. Finally, Propagate refines these predictions through global prototype propagation and local pixel propagation, followed by class-score calibration. We conduct extensive experiments on 10 hyperspectral datasets spanning various environments, with diverse sensors and spatial resolutions. Experimental results show that AMP achieves the highest average OA, AA, and $\kappa$ among all compared methods, outperforming previous state-of-the-art RGB-proxy methods by $+14.8$, $+13.3$, and $+17.6$ points in average OA, AA, and $\kappa\times100$, respectively.
\end{abstract}

\section{Introduction}
\label{sec:intro}

\begin{figure}[t]
    \centering
    \includegraphics[width=\columnwidth]{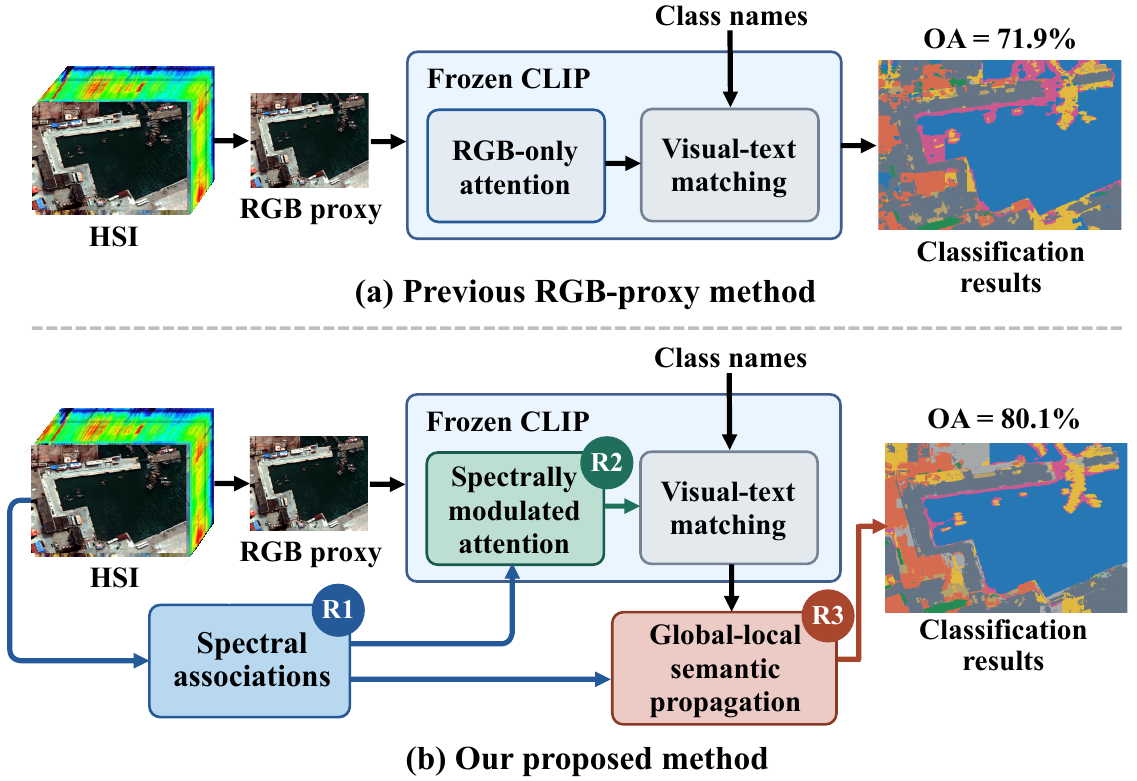}
    \caption{\textbf{Comparison of RGB-proxy methods and our proposed method for zero-shot HSI classification.} (a) Existing RGB-proxy methods convert HSIs into RGB images for CLIP-based prediction, so spectral cues beyond RGB do not directly guide CLIP's visual feature interactions. (b) Our method constructs spectral associations from the full HSI to modulate CLIP attention and guide global--local semantic propagation, producing more accurate classification results. The classification maps are from the QUH-Pingan dataset.}
    \label{fig:intro_overview}
\end{figure}

Hyperspectral image (HSI) classification~\cite{moharram2023landcover} enables fine-grained land-cover mapping, supporting applications such as environmental monitoring~\cite{huang2023wetland,marconi2022trees} and precision agriculture~\cite{aneece2022crop,farmonov2023crop}. The rich spectral information captured by HSIs provides discriminative cues for distinguishing materials with similar visual appearances. However, conventional methods~\cite{chen2016hsi_cnn,roy2020hybridsn,hang2021attentioncnn} typically rely on extensive pixel-level annotations to learn the mapping from these spectral cues to land-cover categories, incurring substantial manual labeling costs that limit their scalability across diverse scenes. Recent advancements in vision-language models (VLMs), such as CLIP~\cite{clip2021}, offer a promising alternative by transferring pretrained semantic knowledge through natural-language descriptions. This opens new opportunities for zero-shot HSI classification without requiring labor-intensive manual annotation.

However, transferring RGB-pretrained VLMs to hyperspectral imagery remains challenging. These models are designed for three-channel inputs, whereas HSIs typically contain hundreds of spectral bands~\cite{ghamisi2017overview,aburaed2023spatial}. A practical approach is to convert HSIs into pseudo-RGB images, enabling pretrained VLMs to generate semantic predictions (see Fig.~\ref{fig:intro_overview} (a)). 
For example, SPECIAL~\cite{special2026} converts HSIs into RGB images through spectral interpolation, upsamples CLIP visual features to pixel resolution under RGB guidance, and matches these features with class-name embeddings to obtain CLIP-based classification results. This strategy leverages the semantic knowledge of pretrained VLMs, but the RGB conversion cannot preserve the full spectral information. SPECIAL further trains a spectral classifier through noisy-label learning to refine CLIP predictions using hyperspectral information. However, since full-spectrum information is incorporated after CLIP inference, it does not directly guide CLIP's visual feature interactions, potentially limiting CLIP's ability to distinguish materials with similar RGB appearances but different spectral signatures. This raises a fundamental challenge: \textit{how to incorporate full-spectrum information into the semantic inference of RGB-pretrained VLMs to better distinguish land-cover classes?}

To address this challenge, we seek to incorporate full-spectrum information into VLM inference while retaining the RGB input interface. Our key insight is that spectral similarities reveal material-related relationships among pixels that complement the semantic knowledge of pretrained VLMs and can be used to guide both semantic matching and prediction refinement. To realize this insight, we identify three design requirements: \requirementtag{1}~establishing spectral associations across the image; \requirementtag{2}~introducing spectral guidance into visual feature interactions for semantic matching; and \requirementtag{3}~refining semantic predictions using both global and local spectral structure. These requirements motivate a training-free design that integrates full-spectrum information into semantic inference and prediction refinement without updating pretrained VLM parameters or training a separate spectral classifier.

Building on this insight, we propose Associate, Match, and Propagate (AMP), a training-free framework that incorporates full-spectrum information into the inference of frozen VLMs for zero-shot HSI classification (as shown in Fig.~\ref{fig:intro_overview} (b)). Specifically, \requirementtag{1}~\mbox{Associate} constructs class-agnostic spectral prototypes and models pixel–prototype and prototype–prototype associations across the image. \requirementtag{2}~Match then projects these associations onto visual patches and combines them with local spectral relations to modulate CLIP's attention, producing pixel-wise semantic predictions through visual–text matching. Finally, \requirementtag{3}~\mbox{Propagate} refines these predictions by combining global semantic propagation over the prototype graph with local propagation among spectrally related pixels. We conduct extensive experiments on 10 hyperspectral datasets spanning urban, agricultural, and coastal environments, with diverse sensors and spatial resolutions. Experimental results show that AMP achieves the highest average OA, AA, and $\kappa\times100$ among all compared methods, outperforming the SPECIAL (PLG)~\cite{special2026} baseline by $+14.8$, $+13.3$, and $+17.6$ points in average OA, AA, and $\kappa\times100$, respectively.

Our main contributions are summarized as follows:

\begin{itemize}
    \item We propose AMP, a training-free framework for zero-shot HSI classification that integrates full-spectrum information into semantic inference and prediction refinement while retaining the RGB input interface and keeping the pretrained VLM frozen.
    \item We develop three complementary components: Associate models class-agnostic spectral relationships; Match uses these relationships to modulate CLIP attention for semantic matching; and Propagate transfers semantic evidence globally and locally to refine pixel-wise predictions.
    \item We evaluate AMP on 10 hyperspectral datasets spanning diverse environments. AMP achieves the highest average OA, AA, and $\kappa\times100$ among the compared methods and improves average OA, AA, and $\kappa\times100$ over SPECIAL by $+14.8$, $+13.3$, and $+17.6$ points, respectively.
\end{itemize}

\section{Related work}
\label{sec:related}

\subsection{Hyperspectral Image Classification}

Supervised methods for hyperspectral image classification learn to distinguish land-cover classes from labeled training samples. Early deep models exploit hyperspectral structure through convolution. SSRN~\cite{ssrn2018} sequentially extracts spectral and spatial features using three-dimensional residual blocks. Subsequent architectures model spectral--spatial dependencies through different mechanisms. SpectralFormer~\cite{spectralformer2022} adopts a Transformer architecture with group-wise spectral embeddings and cross-layer adaptive fusion, whereas MambaHSI~\cite{mambahsi2024} employs spatial and spectral state-space modules for joint feature learning. Despite their expressive performance, these methods remain dependent on labeled training samples, motivating approaches with lower annotation requirements.

Few-shot methods alleviate this dependence by transferring knowledge from source tasks to new scenes with limited labeled support. MSSPN~\cite{msspn2022} constructs class prototypes from multiscale spectral--spatial features, while DeepEMD~\cite{emd_hsi2022} uses an optimal-transport-based distance to compare local feature representations across hyperspectral scenes. Moving beyond task-specific few-shot models, HyperFree~\cite{hyperfree2025} and HyperSAM~\cite{hypersam2026} develop promptable hyperspectral foundation models. Although these models enable prompt-based one-shot classification, their development requires computationally intensive pretraining on large-scale hyperspectral datasets.

Vision-language models offer a promising alternative for zero-shot HSI classification by leveraging pretrained semantic knowledge without pretraining a dedicated hyperspectral foundation model. Following this direction, SPECIAL~\cite{special2026} generates CLIP-based pseudo-labels from RGB proxies and subsequently trains a spectral classifier through noisy-label learning. Although its downstream classifier exploits spectral information, the VLM’s semantic inference remains based on RGB proxies without explicit full-spectrum guidance. In contrast, our training-free framework introduces measured full-spectrum relations into frozen CLIP’s visual attention and further uses these relations to guide global–local semantic propagation.

\begin{figure*}[t]
    \centering
    \includegraphics[width=0.92\textwidth]{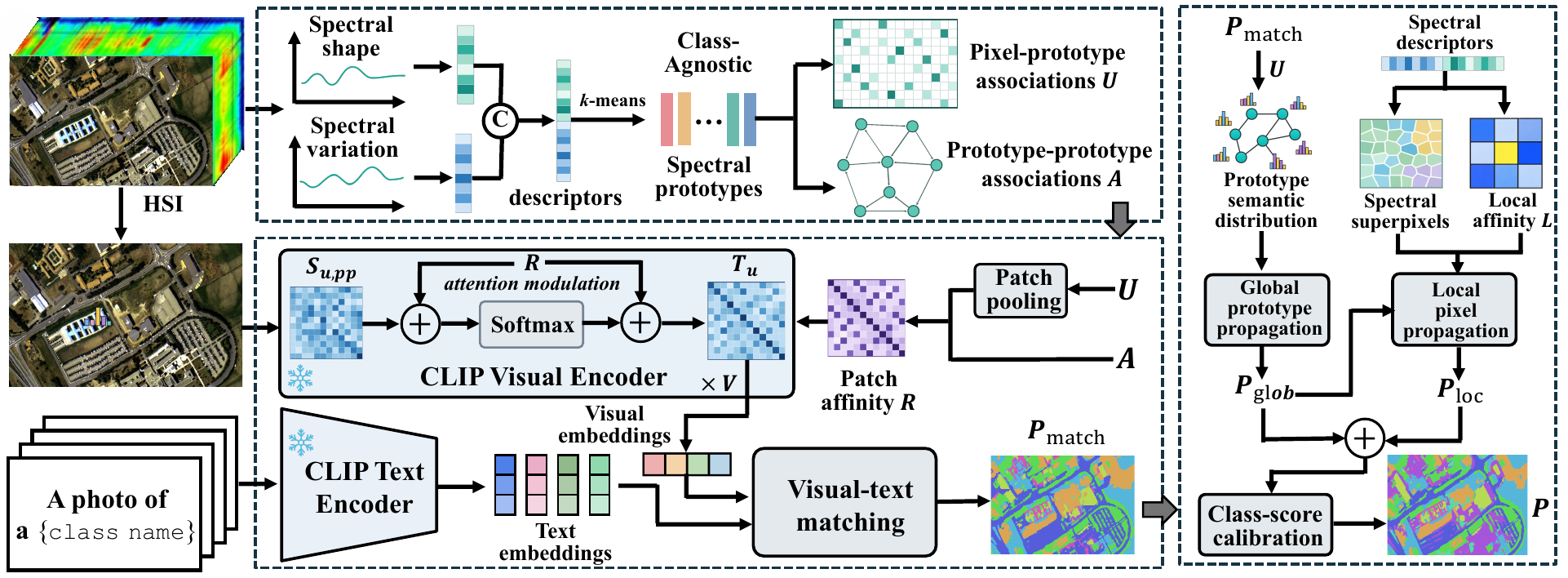}
    \caption{\textbf{Overview of Associate, Match, and Propagate (AMP).}
    Associate constructs spectral prototypes, pixel--prototype memberships $\mathbf U$, and a prototype graph $\mathbf A$ from the HSI.
    Match uses patch affinities derived from these associations to modulate frozen CLIP attention and generates pixel-wise predictions through visual--text matching.
    Propagate refines the predictions through global prototype propagation and {local pixel propagation}.}
    \label{fig:amp_framework}
    \vspace{-3pt}
\end{figure*}

\subsection{Open-Vocabulary Semantic Segmentation}

Open-vocabulary semantic segmentation (OVSS) assigns pixel-level labels from text-specified categories, extending segmentation beyond a fixed training vocabulary. Vision--language models such as CLIP~\cite{clip2021} provide transferable image–text representations, but their image-level contrastive objective does not explicitly establish region–text alignment. To bridge this gap, OVSeg~\cite{ovseg2023} adapts CLIP to masked regions, whereas SAN~\cite{san2023} learns a side network for mask proposals and region recognition. However, these approaches rely on additional task-specific training to adapt pretrained representations for dense prediction.

Training-free approaches instead modify the inference process to improve dense visual representations. SCLIP~\cite{sclip2024} and ClearCLIP~\cite{clearclip2024} revisit the internal operations of CLIP to improve dense visual representations, while GLA-CLIP~\cite{glaclip2026} aligns global and local views to incorporate context across windows. Other methods exploit spatial priors from additional foundation models. Trident~\cite{trident2025} combines CLIP and DINO features with SAM-based aggregation and refinement, and TextRegion~\cite{textregion2025} uses masks to extract text-aligned region representations from frozen image--text models.

In remote sensing, OVSS methods further address variations in object scale and complex spatial layouts. SegEarth-OV~\cite{segearthov2025} improves dense prediction through feature upsampling and global-bias correction, while ReAttnCLIP~\cite{reattnclip2026} reconstructs CLIP’s attention using intermediate-layer features and attention maps.  SegEarth-OV3~\cite{segearthov3} fuses SAM3’s semantic and instance predictions and uses class-presence scores to suppress absent categories.  These approaches improve dense recognition primarily through RGB-derived features and spatial priors. Our training-free framework complements these cues with prototype relations derived from full-spectrum measurements, guiding frozen CLIP’s visual attention and global–local semantic propagation.

\section{Method}
\label{sec:method}

The overall framework of \textbf{Associate, Match, and Propagate (AMP)} is illustrated in Fig.~\ref{fig:amp_framework}. Given a hyperspectral image $\mathbf X\in\mathbb R^{H\times W\times B}$ and a vocabulary of $K$ land-cover classes $\mathcal C=\{c_1,\ldots,c_K\}$, AMP predicts a class for each of the $N=HW$ pixels. To incorporate full-spectrum information into the inference of RGB-pretrained VLMs, AMP combines spectral associations with the semantic knowledge of frozen CLIP. It consists of three stages: Associate, Match, and Propagate. Specifically, Associate constructs class-agnostic spectral prototypes and models pixel--prototype memberships $\mathbf U$ and a prototype graph $\mathbf A$. Match projects these associations onto visual patches to modulate CLIP attention, producing pixel-wise semantic predictions through visual--text matching. Propagate refines these predictions through global prototype propagation and {local pixel propagation}, followed by class-score calibration. Note that AMP is training-free, with all pretrained model weights kept frozen during inference. The following subsections describe the design principles and key mechanisms of each stage.

\subsection{Associate: \texorpdfstring{{\fontsize{10.5}{11}\bfseries\selectfont Class-Agnostic Spectral Associations}}{Class-Agnostic Spectral Associations}}
\label{sec:associate}

RGB-pretrained vision–language models such as CLIP accept three-channel inputs, whereas hyperspectral images contain hundreds of spectral bands. Converting an HSI into an RGB proxy enables CLIP-based inference but cannot preserve the full spectral information. The original spectra provide critical cues for characterizing material-related relationships among pixels. Associate captures these relationships through class-agnostic spectral prototypes, establishing a shared spectral reference across the image. Unlike class prototypes formed from labeled examples, our prototypes capture spectral modes without class labels. Associate connects pixels to these prototypes through a sparse pixel--prototype membership matrix $\mathbf U\in\mathbb R^{N\times M}$ and models relations among prototypes with a graph $\mathbf A\in\mathbb R^{M\times M}$, where $N$ and $M$ denote the numbers of pixels and spectral prototypes, respectively. These associations support the modulation of CLIP attention in the Match stage and the propagation of semantic evidence in the Propagate stage.

\paragraph{Class-agnostic spectral prototypes.}
We represent each pixel with two complementary spectral views. The first applies PCA to $L_2$-normalized spectra to emphasize spectral shape. The second applies PCA to band-standardized spectra with shrinkage whitening to capture magnitude-aware spectral variation. Each view retains 12 components, giving a concatenated descriptor $\phi_i\in\mathbb R^{24}$. For prototype construction, we apply mini-batch $k$-means~\cite{sculley2010webscale} to a uniform sample of descriptors, yielding $M$ spectral prototypes $\{\mu_m\}_{m=1}^{M}$. The number of prototypes is determined by the image size as $M=\operatorname{clip}(\operatorname{round}\sqrt{N},64,512)$.

\vspace{-2pt}
\paragraph{Pixel--prototype relationships.}
To relate each pixel to the image-wide spectral modes, we construct a sparse pixel--prototype membership matrix. Soft memberships allow each pixel to draw on multiple spectral modes, while sparsity keeps the association structure compact. Let $\Delta_{im}=\|\phi_i-\mu_m\|_2^2$ denote the squared distance from pixel descriptor $\phi_i$ to prototype $m$. Denoting the $k_u=3$ nearest prototypes of pixel $i$ by $\mathcal K_i$ and the $j$-th smallest squared distance by $\Delta_{i,(j)}$, we define the adaptive width for each pixel as $s_i=\Delta_{i,(k_u)}-\Delta_{i,(1)}$. For each pixel $i$, we compute membership weights for its $k_u$ nearest prototypes as follows and set the remaining entries to zero:
\begin{equation}
    \mathbf U_{i,\mathcal K_i}
      =\operatorname{softmax}_{m\in\mathcal K_i}
       \!\left(-\frac{\Delta_{im}-\Delta_{i,(1)}}{s_i}\right).
    \label{eq:associate_membership}
\end{equation}
The adaptive width scales the distance differences by the spread of each pixel's neighboring prototypes. The resulting membership matrix $\mathbf U\in\mathbb R^{N\times M}$ has unit row sums and links pixels to the shared spectral prototypes for subsequent attention modulation and semantic propagation.

\vspace{-2pt}
\paragraph{Prototype--prototype relationships.}
To enable information transfer among related spectral modes across the image, we construct a sparse graph over the spectral prototypes. We connect each prototype $\mu_m$ to its $k_a=12$ nearest neighbors. Let $\delta_{mn}=\|\mu_m-\mu_n\|_2^2$ denote the squared Euclidean distance between prototypes $\mu_m$ and $\mu_n$, and let $\sigma_m$ denote the mean squared distance from $\mu_m$ to its $k_a$ nearest neighbors. Following the local-scaling principle~\cite{zelnik2004self}, we compute the affinity of connected prototypes and normalize the resulting graph as
\begin{gather}
    W_{mn} = \exp\!\left(-\frac{\delta_{mn}}
                                  {\sqrt{\sigma_m\sigma_n}}\right),
    \label{eq:associate_prototype_affinity}\\
    \mathbf A = (1-\lambda_{\mathrm{proto}})\operatorname{RowNorm}(\mathbf W)
                   +\lambda_{\mathrm{proto}}\mathbf I_M.
    \label{eq:associate_prototype_graph}
\end{gather}
Here, $\mathbf I_M\in\mathbb R^{M\times M}$ denotes the identity matrix. The coefficient $\lambda_{\mathrm{proto}}=0.1$ balances each prototype's own contribution with those of its neighbors. Entries of $\mathbf W$ outside the neighborhood and on the diagonal are zero. Local scaling adapts prototype affinities to the spectral density of their neighborhoods, while the self-connection retains each prototype's own contribution during information transfer. The resulting graph $\mathbf A\in\mathbb R^{M\times M}$ captures image-wide relationships among spectral prototypes, complementing the pixel--prototype memberships $\mathbf U$.

\subsection{Match: Spectral-Guided Semantic Matching}
\label{sec:match}
Associate establishes class-agnostic spectral associations but does not assign semantic labels to pixels. Frozen CLIP supplies visual--language semantics from an RGB proxy, while its visual feature interactions do not directly incorporate full-spectrum information. Match bridges these complementary cues by projecting spectral associations onto visual patches to modulate CLIP attention. The resulting visual features are matched with class-name embeddings to produce pixel-wise semantic predictions, which provide the initial semantic evidence for the Propagate stage.

\paragraph{Prototype-guided patch affinity.}
CLIP operates on visual patches, whereas Associate establishes spectral associations at the pixel and prototype levels. To establish spectral relationships among visual patches, we transform these associations through the following sequence:
\begin{equation*}
    \underbrace{\mathbf U}_{\text{pixel--prototype}}
    \;\xrightarrow[\text{Eq.~\eqref{eq:associate_patch_membership}}]{}\;
    \underbrace{\mathbf B}_{\text{patch--prototype}}
    \;\xrightarrow[\text{Eq.~\eqref{eq:associate_patch_projection}}]{\mathbf A}\;
    \underbrace{\mathbf R}_{\text{patch--patch}}.
\end{equation*}
We first average the pixel--prototype memberships within each patch:
\begin{equation}
    B_{pm} = \frac{1}{|\Omega_p|}\sum_{j\in\Omega_p}U_{jm}.
    \label{eq:associate_patch_membership}
\end{equation}
Here, $\Omega_p$ denotes the set of pixel indices in patch $p$, and $|\Omega_p|$ is the number of pixels in the patch. The resulting matrix $\mathbf B\in\mathbb R^{T\times M}$ describes the associations between $T$ visual patches and $M$ spectral prototypes, where $B_{pm}$ measures the association of patch $p$ with prototype $m$.

We then measure spectral affinities between patches by aggregating the affinities in the prototype graph $\mathbf A$, weighted by their patch--prototype associations:
\begin{equation}
    \mathbf R =\mathcal N\!\left(\mathbf B\mathbf A\mathbf B^\top\right).
    \label{eq:associate_patch_projection}
\end{equation}
Here, $\mathcal N$ normalizes the projected affinities. The resulting matrix $\mathbf R\in\mathbb R^{T\times T}$ captures spectral relationships among visual patches, connecting pixel- and prototype-level associations to visual feature interactions.

\vspace{-2pt}
\paragraph{Spectral-guided attention modulation.}
We incorporate $\mathbf R$ into the visual-attention block of frozen CLIP so that patch feature aggregation can account for spectral relationships. Given the RGB proxy $\mathbf I$ and class vocabulary $\mathcal C$, the visual and text encoders produce visual tokens and class embeddings. Following SPECIAL, we form three self-similarity branches $\mathbf S_u=\mathbf Z_u\mathbf Z_u^\top/\sqrt d$, where $\mathbf Z_u$ contains the query, key, or value features for $u\in\{q,k,v\}$, and $d$ is the head dimension. Let $\mathbf S_{u,\mathrm{pp}}$ denote the patch--patch block. We modulate its conditional patch attention as
\begin{equation}
    \mathbf T_u
      =(1-\lambda_{\mathrm{att}})\operatorname{softmax}
        \!\left(\mathbf S_{u,\mathrm{pp}}+\log\mathbf R\right)
        +\lambda_{\mathrm{att}}\mathbf R.
    \label{eq:match_spectral_attention}
\end{equation}
Here, $\mathbf T_u\in\mathbb R^{T\times T}$ denotes the spectrally modulated conditional patch-to-patch attention matrix for branch $u$. The first term uses $\mathbf R$ to bias visual attention toward spectrally related patches, and the second directly incorporates the spectral relationships. The coefficient $\lambda_{\mathrm{att}}\in[0,1]$ balances the two terms. For each branch, we retain the original attention weights involving the CLS token and rescale the modulated patch-to-patch weights to preserve their original sum. The modulated attention then aggregates the frozen value features and passes them through the original output projection. Thus, spectral information guides visual feature exchange without updating CLIP's weights.

\begin{table*}[t]
\centering
\small
\setlength{\tabcolsep}{1pt}
\renewcommand{\arraystretch}{1.05}
\captionsetup{skip=4pt}
\caption{Classification results on five urban and campus datasets: Houston 2013, QUH-Qingyun, Pavia University, Pavia Centre, and MUUFL Gulfport. Bold indicates the best performance, and underlined denotes the second-best.}
\label{tab:urban_results}
\footnotesize
\begin{tabularx}{\textwidth}{@{}l|*{4}{*{3}{>{\centering\arraybackslash}X}|}*{3}{>{\centering\arraybackslash}X}@{}}
\hline
\multirow{2}{*}{Method} & \multicolumn{3}{c|}{Houston 2013} & \multicolumn{3}{c|}{QUH-Qingyun} & \multicolumn{3}{c|}{Pavia University} & \multicolumn{3}{c|}{Pavia Centre} & \multicolumn{3}{c}{MUUFL Gulfport} \\
\cline{2-16}
 & OA & AA & $\kappa\times100$ & OA & AA & $\kappa\times100$ & OA & AA & $\kappa\times100$ & OA & AA & $\kappa\times100$ & OA & AA & $\kappa\times100$ \\
\hline
\multicolumn{16}{c}{\textcolor{gray}{\textit{Zero-shot general-domain open-vocabulary segmentation}}} \\
\hline
GEM~\cite{gem2024}~{\fontsize{6}{7.2}\selectfont\color{gray}CVPR\,2024} & 21.7 & 17.1 & 14.4 & 57.6 & 47.0 & 47.1 & 44.6 & 39.5 & 34.6 & 56.2 & 44.9 & 44.7 & 35.0 & 18.2 & 22.2 \\
SCLIP~\cite{sclip2024}~{\fontsize{6}{7.2}\selectfont\color{gray}ECCV\,2024} & 21.5 & 19.3 & 14.3 & 58.4 & 45.2 & 46.5 & 37.6 & 29.9 & 26.5 & 63.4 & 35.9 & 50.5 & 32.8 & 14.2 & 17.7 \\
ClearCLIP~\cite{clearclip2024}~{\fontsize{6}{7.2}\selectfont\color{gray}ECCV\,2024} & 26.1 & 21.2 & 19.0 & 63.4 & 42.2 & 51.3 & 29.8 & 33.6 & 21.0 & 83.0 & 43.3 & 75.1 & 45.5 & 16.9 & 26.8 \\
CDAM~\cite{cdam2025}~{\fontsize{6}{7.2}\selectfont\color{gray}ICLR\,2025} & 21.8 & 18.3 & 14.5 & 64.9 & 42.2 & 53.2 & 42.1 & 37.2 & 32.4 & 83.1 & 49.7 & 75.8 & 51.0 & 19.4 & 31.9 \\
CASS~\cite{cass2025}~{\fontsize{6}{7.2}\selectfont\color{gray}CVPR\,2025} & 31.1 & 27.0 & 25.1 & 58.5 & 41.1 & 45.5 & 64.9 & 38.6 & 54.0 & 81.6 & 46.7 & 73.8 & 55.6 & 19.6 & 32.1 \\
LPOSS~\cite{lposs2025}~{\fontsize{6}{7.2}\selectfont\color{gray}CVPR\,2025} & 19.8 & 19.9 & 12.7 & 52.7 & 49.1 & 42.1 & 58.1 & 32.1 & 37.5 & 76.8 & 33.0 & 64.8 & 58.9 & 22.3 & 43.6 \\
Trident~\cite{trident2025}~{\fontsize{6}{7.2}\selectfont\color{gray}ICCV\,2025} & 15.3 & 12.3 & 7.4 & 67.2 & 47.9 & 56.5 & 58.1 & 32.0 & 45.7 & 87.0 & 50.6 & 81.2 & 53.1 & 17.5 & 26.3 \\
CorrCLIP~\cite{corrclip2025}~{\fontsize{6}{7.2}\selectfont\color{gray}ICCV\,2025} & 29.7 & 27.7 & 23.5 & 69.6 & 49.3 & 59.5 & 61.6 & 29.4 & 45.6 & 59.5 & 36.2 & 46.2 & 54.0 & 18.3 & 32.7 \\
SFP~\cite{sfp2025}~{\fontsize{6}{7.2}\selectfont\color{gray}ICCV\,2025} & 27.6 & 23.8 & 20.9 & 60.2 & 51.5 & 49.2 & 56.6 & 32.6 & 45.0 & 83.4 & 43.8 & 75.9 & 42.5 & 19.8 & 28.0 \\
GLA-CLIP~\cite{glaclip2026}~{\fontsize{6}{7.2}\selectfont\color{gray}CVPR\,2026} & 40.1 & 33.6 & 34.5 & 56.7 & 48.5 & 44.1 & 60.6 & 40.9 & 49.8 & 86.1 & 52.5 & 80.1 & 63.2 & 28.0 & 47.6 \\
PEARL~\cite{pearl2026}~{\fontsize{6}{7.2}\selectfont\color{gray}CVPR\,2026} & 17.0 & 13.4 & 9.1 & 57.7 & 43.0 & 44.3 & 63.7 & 36.1 & 52.4 & 79.2 & 41.3 & 70.7 & 57.5 & 22.6 & 39.2 \\
VIP~\cite{vip2026}~{\fontsize{6}{7.2}\selectfont\color{gray}ICML\,2026} & 38.0 & 35.3 & 32.2 & 67.4 & \textbf{71.2} & 61.6 & 36.4 & 36.4 & 26.4 & 87.9 & 60.7 & 82.6 & 49.2 & 19.7 & 32.8 \\
\hline
\multicolumn{16}{c}{\textcolor{gray}{\textit{Zero-shot remote-sensing open-vocabulary segmentation}}} \\
\hline
SegEarth-OV~\cite{segearthov2025}~{\fontsize{6}{7.2}\selectfont\color{gray}CVPR\,2025} & 45.0 & 39.6 & 39.9 & 61.0 & 50.7 & 49.2 & \textbf{70.1} & 47.6 & \underline{60.7} & 85.5 & 50.9 & 79.0 & 65.5 & 31.0 & 51.5 \\
SegEarth-OV3~\cite{segearthov3}~{\fontsize{6}{7.2}\selectfont\color{gray}arXiv\,2026} & 50.3 & 46.2 & 46.0 & \underline{71.4} & \underline{61.2} & \underline{61.7} & 37.6 & 44.7 & 29.4 & 77.6 & \underline{62.4} & 69.5 & \underline{75.3} & \underline{48.2} & \underline{67.4} \\
\hline
\multicolumn{16}{c}{\textcolor{gray}{\textit{One-shot hyperspectral image classification}}} \\
\hline
HyperFree~\cite{hyperfree2025}~{\fontsize{6}{7.2}\selectfont\color{gray}CVPR\,2025} & 34.9 & 43.9 & 30.1 & 52.2 & 53.6 & 41.4 & 50.0 & 46.6 & 40.5 & 76.9 & 46.3 & 67.7 & 14.1 & 29.6 & 10.3 \\
\hline
\multicolumn{16}{c}{\textcolor{gray}{\textit{Zero-shot hyperspectral image classification}}} \\
\hline
SPECIAL (PLG)~\cite{special2026}~{\fontsize{6}{7.2}\selectfont\color{gray}TGRS\,2026} & \underline{55.6} & \underline{51.6} & \underline{51.4} & 56.5 & 47.5 & 43.7 & \underline{65.4} & 46.4 & 55.7 & 87.6 & 56.1 & 82.0 & 69.4 & 35.2 & 57.4 \\
SPECIAL (full)~\cite{special2026}~{\fontsize{6}{7.2}\selectfont\color{gray}TGRS\,2026} & 47.9 & 42.8 & 43.1 & 60.6 & 51.5 & 50.1 & 60.3 & \underline{52.5} & 50.2 & \underline{90.3} & \textbf{71.5} & \underline{86.3} & 62.8 & 38.2 & 52.2 \\
\rowcolor{black!10} \textbf{AMP (Ours)} & \textbf{71.3} & \textbf{70.4} & \textbf{68.9} & \textbf{75.8} & 60.1 & \textbf{68.6} & \textbf{70.1} & \textbf{56.2} & \textbf{61.1} & \textbf{91.4} & 61.7 & \textbf{87.7} & \textbf{79.7} & \textbf{59.6} & \textbf{73.6} \\
\hline
\end{tabularx}
\vspace{-3pt}
\end{table*}

\vspace{-2pt}
\paragraph{Dense semantic matching.}
To translate the spectral-guided visual features into pixel-wise semantic predictions, we upsample them using the frozen SimFeatUp module and match them with CLIP's class-name embeddings. Following SPECIAL's dense prediction procedure, we aggregate and normalize these predictions to obtain the full-resolution class distribution $P_{\mathrm{match}}\in\mathbb R^{N\times K}$, which provides the semantic input to the Propagate stage. Here, $N$ is the number of pixels, $K$ is the number of land-cover classes, and $P_{\mathrm{match},ik}$ denotes the probability of pixel $i$ belonging to class $k$.

\subsection{Propagate: \texorpdfstring{{\fontsize{10.5}{11}\bfseries\selectfont Global--Local Semantic Propagation}}{Global--Local Semantic Propagation}}
\label{sec:propagate}

Match produces a class prediction for each pixel from its visual--text matching scores. However, the same material may be recognized with different confidence across the image. Propagate refines these predictions by sharing semantic evidence among spectrally related pixels, so that pixels with uncertain predictions can benefit from stronger semantic evidence elsewhere. Global prototype propagation transfers this evidence across the image, while {local pixel propagation} incorporates complementary spatial context from nearby pixels and regions. The resulting predictions are calibrated to produce the final class distribution.

\paragraph{Global prototype propagation.}
Spectrally related pixels may occur in different parts of an image. To share their semantic evidence, we initialize the semantic distribution $Q_m^{(0)}$ of each prototype $m$ by aggregating the Match predictions according to their prototype memberships and prediction confidence. A prototype without pixel support receives a uniform class distribution. We propagate prototype-level semantic evidence over the graph $\mathbf A$, then project it back to pixels through $\mathbf U$:
\begin{gather}
    Q^{(\ell_{\mathrm{glob}}+1)}=\lambda_{\mathrm{glob}} Q^{(0)}+(1-\lambda_{\mathrm{glob}})\mathbf A Q^{(\ell_{\mathrm{glob}})},
    \label{eq:propagate_prototype_update}\\
    P_{\mathrm{glob}}=\mathcal N\!\left(
         P_{\mathrm{match}}+\mathbf UQ^{(L_{\mathrm{glob}})}\right).
    \label{eq:propagate_prototype_diffusion}
\end{gather}
Here, $\ell_{\mathrm{glob}}=0,\ldots,L_{\mathrm{glob}}-1$ indexes the global propagation step, $L_{\mathrm{glob}}=3$ is the number of global propagation steps, and $Q^{(\ell_{\mathrm{glob}})}\in\mathbb R^{M\times K}$ contains the semantic scores of all prototypes at that step. The restart coefficient $\lambda_{\mathrm{glob}}\in(0,1)$ balances the initial prototype distribution $Q^{(0)}$ with evidence from connected prototypes. The resulting class distribution $P_{\mathrm{glob}}\in\mathbb R^{N\times K}$ combines the Match predictions with image-wide semantic evidence from the prototype graph.

\vspace{-2pt}
\paragraph{{Local pixel propagation.}}
To incorporate local spatial context, we construct spectral superpixels with SLIC~\cite{slic2012} on the spectral-shape features. Within each region, we aggregate the global predictions according to their prediction confidence and combine the region distribution with each pixel's prediction. The contribution of the region is guided by the pixel's prediction confidence and the region's spectral consistency, yielding a region-supported semantic anchor $S$. Here, $S\in\mathbb R^{N\times K}$ contains the region-supported class distributions of all $N$ pixels over $K$ classes and serves as a fixed reference during local propagation. We then construct a pixel affinity graph $\mathbf L$ from the two spectral views, following the local affinity principle of PAMR~\cite{pamr2020}. Here, $\mathbf L\in\mathbb R^{N\times N}$ is sparse, with $L_{ij}$ denoting the normalized spectral affinity that weights the contribution of neighboring pixel $j$ to pixel $i$. Starting from $Y^{(0)}=S$, we propagate semantic evidence through local neighborhoods as
\begin{gather}
    Y^{(\ell_{\mathrm{loc}}+1)}=\lambda_{\mathrm{loc}}S+(1-\lambda_{\mathrm{loc}})\mathbf L Y^{(\ell_{\mathrm{loc}})},
    \label{eq:propagate_local_update}\\
    P_{\mathrm{loc}}=\mathcal N\!\left(Y^{(L_{\mathrm{loc}})}\right).
    \label{eq:propagate_local_output}
\end{gather}
where $\ell_{\mathrm{loc}}=0,\ldots,L_{\mathrm{loc}}-1$ indexes the local propagation step, $L_{\mathrm{loc}}=3$ is the number of local propagation steps, and $\lambda_{\mathrm{loc}}\in(0,1)$ is the restart coefficient. The resulting class distribution $P_{\mathrm{loc}}\in\mathbb R^{N\times K}$ contains the pixel-wise class probabilities refined using local spectral and spatial information. We then average the global and local predictions to produce the final propagated class probabilities $P$.

\vspace{-2pt}
\paragraph{Class-score calibration.}
To account for differences in class response distributions, we calibrate the propagated predictions $P$ using image-wide prediction statistics. We first standardize transformed scores within each class and combine their sigmoid responses with the propagated predictions. We then adjust each class using its mean and maximum predicted scores over the image, and normalize the results to obtain the final class distribution. The predicted class for each pixel is the one with the highest score.

\section{Experiments}
\label{sec:experiments}

\subsection{Experimental Setup}

\paragraph{Datasets.}
We evaluate on 10 hyperspectral datasets grouped by their predominant land-cover context: urban and campus scenes (Houston 2013~\cite{houston2013_debes2014}, QUH-Qingyun~\cite{quh_fu2023}, Pavia University~\cite{pavia_scenes}, Pavia Centre~\cite{pavia_scenes} and MUUFL Gulfport~\cite{muufl_gader2013}); agricultural and rural mixed scenes (Chikusei~\cite{chikusei_yokoya2016}, Trento~\cite{trento_ghamisi2017}, and WHU-Hi-HanChuan~\cite{whuhi_zhong2020}); and coastal wetland and port scenes (KSC~\cite{ksc_ham2005} and QUH-Pingan~\cite{quh_fu2023}). These scenes span different spatial resolutions, sensors, and land-cover categories.

\begin{table*}[t]
\centering
\small
\setlength{\tabcolsep}{1pt}
\renewcommand{\arraystretch}{1.05}
\captionsetup{skip=4pt}
\caption{Classification results on agricultural and rural mixed scenes (Chikusei, WHU-Hi-HanChuan, and Trento) and coastal wetland and port scenes (KSC and QUH-Pingan). Bold indicates the best performance, and underlined denotes the second-best.}
\label{tab:rural_coastal_combined}
\footnotesize
\begin{tabularx}{\textwidth}{@{}l|*{4}{*{3}{>{\centering\arraybackslash}X}|}*{3}{>{\centering\arraybackslash}X}@{}}
\hline
\multirow{3}{*}{Method} & \multicolumn{9}{c|}{Agricultural and rural mixed scenes} & \multicolumn{6}{c}{Coastal wetland and port scenes} \\
\cline{2-16}
 & \multicolumn{3}{c|}{Chikusei} & \multicolumn{3}{c|}{WHU-Hi-HanChuan} & \multicolumn{3}{c|}{Trento} & \multicolumn{3}{c|}{KSC} & \multicolumn{3}{c}{QUH-Pingan} \\
\cline{2-16}
 & OA & AA & $\kappa\times100$ & OA & AA & $\kappa\times100$ & OA & AA & $\kappa\times100$ & OA & AA & $\kappa\times100$ & OA & AA & $\kappa\times100$ \\
\hline
\multicolumn{16}{c}{\textcolor{gray}{\textit{Zero-shot general-domain open-vocabulary segmentation}}} \\
\hline
GEM~\cite{gem2024}~{\fontsize{6}{7.2}\selectfont\color{gray}CVPR\,2024} & 29.4 & 21.6 & 23.7 & 25.5 & 19.4 & 19.1 & 71.1 & 51.6 & 60.4 & 42.1 & 31.7 & 28.5 & 54.3 & 47.7 & 42.0 \\
SCLIP~\cite{sclip2024}~{\fontsize{6}{7.2}\selectfont\color{gray}ECCV\,2024} & 36.3 & 20.0 & 25.8 & 24.0 & 16.7 & 18.1 & 66.2 & 57.3 & 56.5 & 42.8 & 33.1 & 29.0 & 53.8 & 29.6 & 35.5 \\
ClearCLIP~\cite{clearclip2024}~{\fontsize{6}{7.2}\selectfont\color{gray}ECCV\,2024} & 45.0 & 28.4 & 34.2 & 25.5 & 18.3 & 18.9 & 72.1 & 49.9 & 60.7 & 40.9 & 19.8 & 12.8 & 62.9 & 46.7 & 46.5 \\
CDAM~\cite{cdam2025}~{\fontsize{6}{7.2}\selectfont\color{gray}ICLR\,2025} & 46.4 & 27.5 & 35.7 & 37.2 & 24.8 & 30.1 & 74.4 & 49.4 & 63.8 & 53.0 & 29.8 & 32.0 & 60.7 & 51.3 & 47.8 \\
CASS~\cite{cass2025}~{\fontsize{6}{7.2}\selectfont\color{gray}CVPR\,2025} & 51.0 & 22.2 & 41.3 & 35.9 & 24.3 & 29.2 & 76.0 & 54.7 & 66.6 & 51.8 & 28.6 & 30.0 & 72.4 & 52.0 & 60.5 \\
LPOSS~\cite{lposs2025}~{\fontsize{6}{7.2}\selectfont\color{gray}CVPR\,2025} & 17.7 & 7.2 & 4.0 & 8.7 & 11.7 & 4.6 & 54.0 & 60.0 & 43.4 & 27.4 & 28.6 & 18.4 & 53.4 & 36.4 & 38.2 \\
Trident~\cite{trident2025}~{\fontsize{6}{7.2}\selectfont\color{gray}ICCV\,2025} & 49.3 & 26.4 & 40.3 & 29.1 & 19.0 & 22.9 & 79.8 & 58.3 & 71.8 & 51.8 & 28.6 & 30.0 & 71.2 & 59.8 & 60.0 \\
CorrCLIP~\cite{corrclip2025}~{\fontsize{6}{7.2}\selectfont\color{gray}ICCV\,2025} & 49.9 & 25.8 & 41.4 & 14.0 & 14.4 & 10.7 & 78.8 & 66.7 & 71.8 & \underline{62.5} & 39.0 & \underline{48.1} & 67.6 & 49.6 & 53.8 \\
SFP~\cite{sfp2025}~{\fontsize{6}{7.2}\selectfont\color{gray}ICCV\,2025} & 53.9 & 31.6 & 45.1 & 28.8 & 19.9 & 22.1 & 72.4 & 53.1 & 62.5 & 46.2 & 26.2 & 26.1 & 72.0 & 52.4 & 60.2 \\
GLA-CLIP~\cite{glaclip2026}~{\fontsize{6}{7.2}\selectfont\color{gray}CVPR\,2026} & 57.6 & 39.1 & 49.2 & 45.0 & 28.0 & 37.6 & 80.0 & 59.0 & 72.1 & 50.6 & 28.0 & 28.8 & 76.1 & 61.0 & 64.8 \\
PEARL~\cite{pearl2026}~{\fontsize{6}{7.2}\selectfont\color{gray}CVPR\,2026} & 37.2 & 25.1 & 27.5 & 20.0 & 18.7 & 15.2 & 60.9 & 51.2 & 50.5 & 51.8 & 28.6 & 30.0 & 71.3 & 43.7 & 57.5 \\
VIP~\cite{vip2026}~{\fontsize{6}{7.2}\selectfont\color{gray}ICML\,2026} & 41.6 & 25.9 & 29.3 & 48.7 & 29.3 & 41.9 & 49.3 & 41.1 & 34.1 & 51.1 & 28.3 & 31.2 & 55.3 & 59.3 & 43.6 \\
\hline
\multicolumn{16}{c}{\textcolor{gray}{\textit{Zero-shot remote-sensing open-vocabulary segmentation}}} \\
\hline
SegEarth-OV~\cite{segearthov2025}~{\fontsize{6}{7.2}\selectfont\color{gray}CVPR\,2025} & 47.7 & 40.8 & 39.9 & 22.7 & 22.2 & 18.0 & 55.8 & 59.7 & 47.1 & 50.9 & 28.6 & 30.9 & 67.8 & 54.8 & 54.5 \\
SegEarth-OV3~\cite{segearthov3}~{\fontsize{6}{7.2}\selectfont\color{gray}arXiv\,2026} & 43.3 & 33.2 & 35.2 & 53.7 & 39.7 & 47.7 & \underline{84.7} & \textbf{79.2} & \underline{78.8} & 17.8 & 14.3 & 0.0 & \underline{78.3} & \textbf{74.9} & \underline{69.0} \\
\hline
\multicolumn{16}{c}{\textcolor{gray}{\textit{One-shot hyperspectral image classification}}} \\
\hline
HyperFree~\cite{hyperfree2025}~{\fontsize{6}{7.2}\selectfont\color{gray}CVPR\,2025} & 58.8 & \textbf{63.0} & 52.5 & \underline{55.5} & \underline{40.0} & \underline{48.8} & \textbf{86.8} & 71.0 & \textbf{82.1} & 45.8 & \textbf{58.3} & 37.2 & 67.1 & 61.0 & 54.5 \\
\hline
\multicolumn{16}{c}{\textcolor{gray}{\textit{Zero-shot hyperspectral image classification}}} \\
\hline
SPECIAL (PLG)~\cite{special2026}~{\fontsize{6}{7.2}\selectfont\color{gray}TGRS\,2026} & 50.6 & 43.6 & 43.2 & 21.9 & 21.8 & 17.4 & 57.5 & 60.7 & 48.2 & 59.7 & 37.4 & 45.0 & 71.9 & 56.7 & 59.2 \\
SPECIAL (full)~\cite{special2026}~{\fontsize{6}{7.2}\selectfont\color{gray}TGRS\,2026} & \underline{64.4} & 50.8 & \underline{58.7} & 45.8 & 29.4 & 39.1 & 44.0 & 44.6 & 36.5 & 33.0 & 29.4 & 20.5 & 73.2 & 64.2 & 62.5 \\
\rowcolor{black!10} \textbf{AMP (Ours)} & \textbf{65.3} & \underline{54.7} & \textbf{59.8} & \textbf{55.7} & \textbf{41.2} & \textbf{49.9} & 78.5 & \underline{72.0} & 70.4 & \textbf{70.9} & \underline{50.0} & \textbf{62.0} & \textbf{84.9} & \underline{64.4} & \textbf{77.4} \\
\hline
\end{tabularx}
\vspace{-3pt}
\end{table*}

\vspace{-2pt}
\paragraph{Evaluation metrics.}
Classification performance is evaluated using overall accuracy (OA), average accuracy (AA), and the Kappa coefficient ($\kappa$). OA measures the proportion of correctly classified test pixels, while AA averages per-class accuracies with equal weight across classes. The Kappa coefficient quantifies agreement between predicted and reference labels beyond chance. OA and AA are reported as percentages, and $\kappa$ is multiplied by 100.

\vspace{-2pt}
\paragraph{Compared Methods.}
We compare against 16 methods in four categories: (1) \emph{zero-shot general-domain open-vocabulary segmentation}: GEM~\cite{gem2024}, SCLIP~\cite{sclip2024}, ClearCLIP~\cite{clearclip2024}, CDAM~\cite{cdam2025}, CASS~\cite{cass2025}, LPOSS~\cite{lposs2025}, Trident~\cite{trident2025}, CorrCLIP~\cite{corrclip2025}, SFP~\cite{sfp2025}, GLA-CLIP~\cite{glaclip2026}, PEARL~\cite{pearl2026} and VIP~\cite{vip2026}; (2) \emph{zero-shot remote-sensing open-vocabulary segmentation}: SegEarth-OV~\cite{segearthov2025} and SegEarth-OV3~\cite{segearthov3}; (3) \emph{one-shot hyperspectral image classification}: HyperFree~\cite{hyperfree2025}; and (4) \emph{zero-shot hyperspectral image classification}: SPECIAL~\cite{special2026}. The segmentation methods use RGB proxies.

\vspace{-2pt}
\paragraph{Implementation details.}
We implement AMP in PyTorch using a frozen CLIP ViT-B/16~\cite{clip2021} and the frozen SimFeatUp module from SPECIAL~\cite{special2026}. Following SPECIAL, we construct class embeddings using 80 ImageNet prompt templates. For each hyperspectral image, we construct a fixed RGB proxy from selected bands. We apply sliding window inference using $224\times224$ sliding windows with a stride of 112. Experiments are conducted on one NVIDIA GeForce RTX 4090 GPU.

\subsection{Main Results}

\paragraph{Quantitative Results.}
Tables~\ref{tab:urban_results} and~\ref{tab:rural_coastal_combined} report classification results on 10 datasets. We highlight three observations. (1) Our training-free AMP achieves the highest average OA, AA, and $\kappa\times100$ among all compared methods, with scores of 74.4, 59.0, and 67.9, respectively. Compared with the SPECIAL (PLG) baseline, AMP improves these metrics by $+14.8$, $+13.3$, and $+17.6$ points. (2) Using the same CLIP backbone, AMP outperforms GLA-CLIP, the RGB-proxy segmentation method with the highest average OA, by $+12.8$, $+17.2$, and $+17.1$ points in OA, AA, and $\kappa\times100$. (3) Without additional hyperspectral pretraining, AMP also outperforms the one-shot method HyperFree, with gains of $+20.2$, $+7.7$, and $+21.4$ points across the three metrics.

\begin{figure}[t]
    \centering
    \includegraphics[width=\columnwidth]{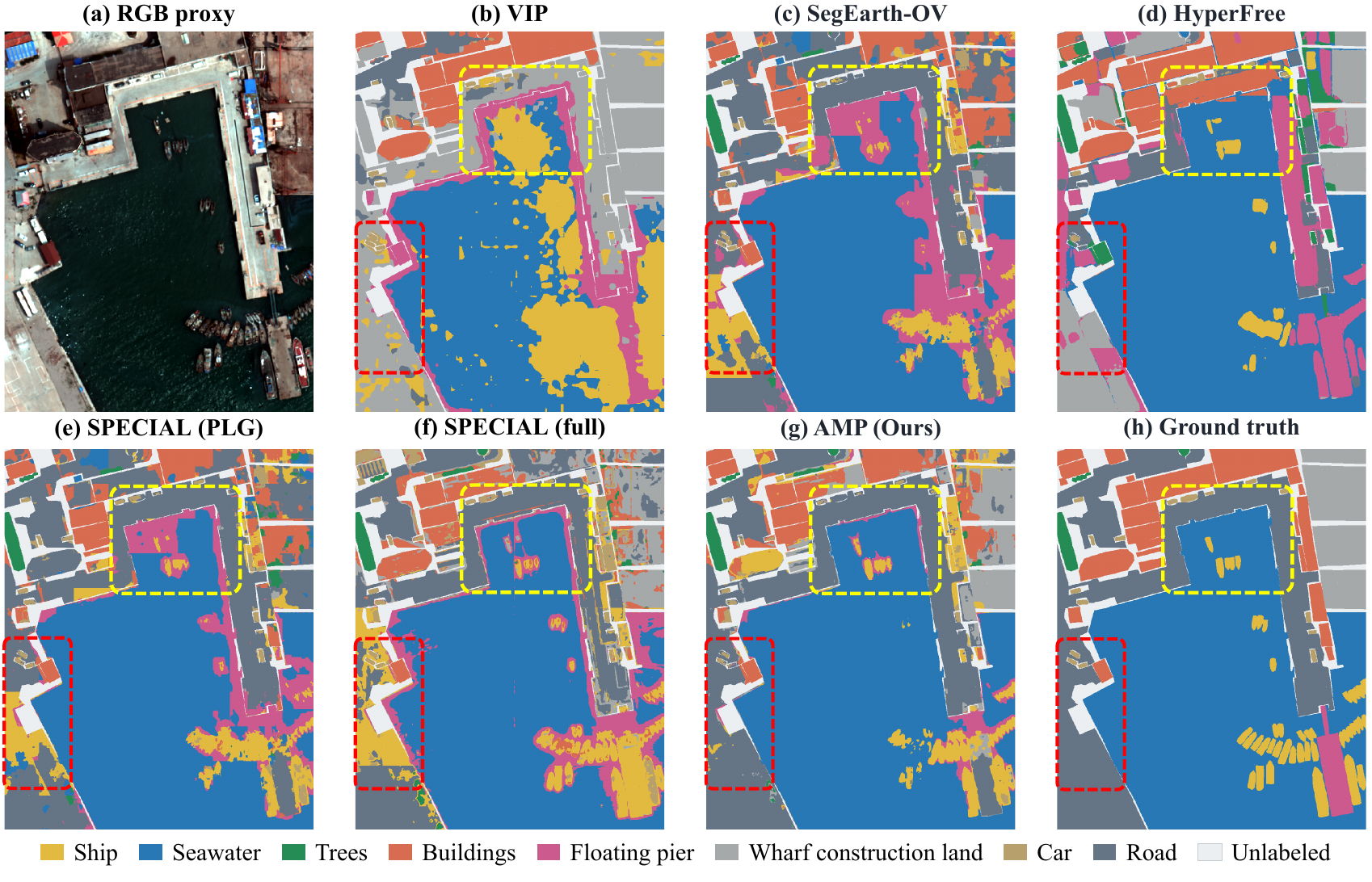}
    \caption{Qualitative comparison results on the QUH-Pingan dataset.}
    \label{fig:qualitative_pingan}
    \vspace{-3pt}
\end{figure}

\vspace{-2pt}
\paragraph{Qualitative Results.}
Figure~\ref{fig:qualitative_pingan} presents qualitative comparisons on QUH-Pingan. In the yellow-boxed region, VIP misclassifies substantial portions of seawater as ships, while SegEarth-OV and SPECIAL (PLG) confuse seawater with floating piers. In the red-boxed region, SegEarth-OV and SPECIAL (full) misclassify parts of the road as ships. In contrast, AMP better preserves the seawater and road regions, producing predictions that more closely match the ground truth.

\subsection{Ablation Study and Analysis}

\paragraph{Overall Framework Ablation.}
Table~\ref{tab:overall_component_analysis} reports the overall component comparison. Associate is not listed separately because it constructs class-agnostic spectral associations for Match and Propagate without producing standalone class predictions. Table~\ref{tab:overall_component_analysis} shows that, compared with the SPECIAL (PLG) baseline, spectral-guided Matching achieves gains of $+5.7$, $+5.2$, and $+6.9$ points in average OA, AA, and $\kappa\times100$. Global--local propagation further improve these metrics by $+9.1$, $+8.1$, and $+10.7$ points. The consistent gains across all three metrics support the effectiveness of both stages.

\begin{table}[t]
\centering
\small
\setlength{\tabcolsep}{0pt}
\renewcommand{\arraystretch}{1.16}
\newcommand{\stepgain}[1]{{\fontsize{6}{7}\selectfont(\textcolor[rgb]{0.93333,0.0706,0.53725}{\textbf{#1}})}}
\caption{Stepwise component ablation: average OA/AA/$\kappa\times100$ over 10 datasets.}
\label{tab:overall_component_analysis}
\begin{tabular}{@{}>{\raggedright\arraybackslash}m{.535\columnwidth}@{}|@{}>{\centering\arraybackslash}m{.151\columnwidth}@{}>{\centering\arraybackslash}m{.151\columnwidth}@{}>{\centering\arraybackslash}m{.151\columnwidth}@{}}
\hline
\textbf{Method} & \textbf{OA} & \textbf{AA} & $\boldsymbol{\kappa\times100}$ \\
\hline
SPECIAL (PLG)~\cite{special2026} (baseline) & 59.6 & 45.7 & 50.3 \\
\enspace + Spectral-guided Matching~\hyperref[sec:match]{\S\ref*{sec:match}} & 65.3\stepgain{+5.7} & 50.9\stepgain{+5.2} & 57.2\stepgain{+6.9} \\
\rowcolor{black!10}
\enspace + Global--local Propagation~\hyperref[sec:propagate]{\S\ref*{sec:propagate}} & \textbf{74.4}\stepgain{+9.1} & \textbf{59.0}\stepgain{+8.1} & \textbf{67.9}\stepgain{+10.7} \\
\hline
\end{tabular}
\vspace{-3pt}
\end{table}

\vspace{-2pt}
\paragraph{Associate Component Analysis.} 
Table~\ref{tab:associate_component_analysis} shows that sequentially introducing dual views, soft pixel--prototype memberships $\mathbf U$, and a prototype graph $\mathbf A$ improves OA by $+3.9$, $+0.9$, and $+3.2$ points, respectively. Combining all three components achieves OA, AA, and $\kappa\times100$ scores of 74.4, 59.0, and 67.9, with gains of $+8.0$, $+6.7$, and $+10.2$ points over the baseline. These results highlight the benefit of combining dual-view spectral representations with the joint modeling of pixel--prototype and prototype--prototype associations.

\begin{table}[t]
\centering
\small
\setlength{\tabcolsep}{0pt}
\renewcommand{\arraystretch}{1.16}
\definecolor{associatecheck}{HTML}{008000}
\definecolor{associatecross}{HTML}{B30000}
\def\associateon{{\color{associatecheck}\ding{51}}}
\def\associateoff{{\color{associatecross}\ding{55}}}
\caption{Associate ablation: average OA/AA/$\kappa\times100$ over 10 datasets. When Dual view, Matrix $\mathbf U$, and Graph $\mathbf A$ are all unchecked, Associate uses the shape view, hard assignment, and an identity graph.}
\label{tab:associate_component_analysis}
\begin{tabular}{@{}>{\centering\arraybackslash}m{.19\columnwidth}@{}>{\centering\arraybackslash}m{.19\columnwidth}@{}>{\centering\arraybackslash}m{.19\columnwidth}@{}|@{}>{\centering\arraybackslash}m{.135\columnwidth}@{}>{\centering\arraybackslash}m{.135\columnwidth}@{}>{\centering\arraybackslash}m{.15\columnwidth}@{}}
\hline
\textbf{Dual view} & \textbf{Matrix} $\mathbf U$ & \textbf{Graph} $\mathbf A$ & \textbf{OA} & \textbf{AA} & $\boldsymbol{\kappa\times100}$ \\
\hline
\associateoff & \associateoff & \associateoff & 66.3 & 52.3 & 57.8 \\
\associateon & \associateoff & \associateoff & 70.3 & 54.5 & 62.7 \\
\associateon & \associateon & \associateoff & 71.2 & 55.3 & 63.8 \\
\hline
\rowcolor{black!10}
\associateon & \associateon & \associateon & \textbf{74.4} & \textbf{59.0} & \textbf{67.9} \\
\hline
\end{tabular}
\vspace{-3pt}
\end{table}

\vspace{-2pt}
\paragraph{Match Component Analysis.}
Table~\ref{tab:match_component_analysis} shows that local spectral attention alone improves OA, AA, and $\kappa\times100$ by $+4.9$, $+6.3$, and $+5.1$ points over the RGB-only baseline. Incorporating prototype-guided patch affinity further improves these metrics by $+2.3$, $+1.4$, and $+2.6$ points over the local-only configuration, achieving scores of 74.4, 59.0, and 67.9. These results highlight the benefit of prototype-guided patch affinity for spectral attention modulation.

\begin{table}[t]
\centering
\small
\setlength{\tabcolsep}{0pt}
\renewcommand{\arraystretch}{1.16}
\definecolor{matchcheck}{HTML}{008000}
\definecolor{matchcross}{HTML}{B30000}
\def\matchon{{\color{matchcheck}\ding{51}}}
\def\matchoff{{\color{matchcross}\ding{55}}}
\caption{Match ablation: average OA/AA/$\kappa\times100$ over 10 datasets. When Proto. affinity and Spectral attn. are both unchecked, Match uses RGB-only attention. When only Spectral attn. is checked, attention is guided by patch affinities obtained by fusing the two spectral views within each window.}
\label{tab:match_component_analysis}
\begin{tabular}{@{}>{\centering\arraybackslash}m{.285\columnwidth}@{}>{\centering\arraybackslash}m{.285\columnwidth}@{}|@{}>{\centering\arraybackslash}m{.135\columnwidth}@{}>{\centering\arraybackslash}m{.135\columnwidth}@{}>{\centering\arraybackslash}m{.15\columnwidth}@{}}
\hline
\textbf{Proto. affinity} & \textbf{Spectral attn.} & \textbf{OA} & \textbf{AA} & $\boldsymbol{\kappa\times100}$ \\
\hline
\matchoff & \matchoff & 67.2 & 51.3 & 60.2 \\
\matchoff & \matchon & 72.1 & 57.6 & 65.3 \\
\hline
\rowcolor{black!10}
\matchon & \matchon & \textbf{74.4} & \textbf{59.0} & \textbf{67.9} \\
\hline
\end{tabular}
\vspace{-3pt}
\end{table}

\vspace{-2pt}
\paragraph{Propagate Component Analysis.}
Table~\ref{tab:propagate_component_analysis} shows that global prototype propagation improves OA by $+3.3$ points over the Match-only baseline, while subsequent local pixel propagation further improves OA by $+3.6$ points. Applying final class-score calibration improves OA, AA, and $\kappa\times100$ by $+2.2$, $+1.3$, and $+3.4$ points over the uncalibrated global--local output. The complete pipeline achieves scores of 74.4, 59.0, and 67.9, with gains of $+9.1$, $+8.1$, and $+10.7$ points over the Match-only baseline. These results highlight the benefit of combining global--local propagation with class-score calibration.

\begin{table}[t]
\centering
\small
\setlength{\tabcolsep}{0pt}
\renewcommand{\arraystretch}{1.16}
\definecolor{propagatecheck}{HTML}{008000}
\definecolor{propagatecross}{HTML}{B30000}
\def\propagateon{{\color{propagatecheck}\ding{51}}}
\def\propagateoff{{\color{propagatecross}\ding{55}}}
\caption{Propagate ablation: average OA/AA/$\kappa\times100$ over 10 datasets. When Global, Local, and Calibration are all unchecked, the prediction comes directly from the Match stage.}
\label{tab:propagate_component_analysis}
\begin{tabular}{@{}>{\centering\arraybackslash}m{.19\columnwidth}@{}>{\centering\arraybackslash}m{.19\columnwidth}@{}>{\centering\arraybackslash}m{.19\columnwidth}@{}|@{}>{\centering\arraybackslash}m{.135\columnwidth}@{}>{\centering\arraybackslash}m{.135\columnwidth}@{}>{\centering\arraybackslash}m{.15\columnwidth}@{}}
\hline
\textbf{Global} & \textbf{Local} & \textbf{Calibration} & \textbf{OA} & \textbf{AA} & $\boldsymbol{\kappa\times100}$ \\
\hline
\propagateoff & \propagateoff & \propagateoff & 65.3 & 50.9 & 57.2 \\
\propagateon & \propagateoff & \propagateoff & 68.6 & 53.8 & 60.4 \\
\propagateon & \propagateon & \propagateoff & 72.2 & 57.7 & 64.5 \\
\hline
\rowcolor{black!10}
\propagateon & \propagateon & \propagateon & \textbf{74.4} & \textbf{59.0} & \textbf{67.9} \\
\hline
\end{tabular}
\vspace{-3pt}
\end{table}

\vspace{-2pt}
\paragraph{Complexity Analysis.}
Table~\ref{tab:complexity_analysis} compares end-to-end inference latency, peak allocated GPU memory, and OA on Houston 2013. AMP achieves the highest reported OA of 71.34~\%, with an end-to-end latency of 49.94s and peak allocated GPU memory of 1.39~GB. Compared with SPECIAL (PLG), AMP improves OA by 15.77\%, with an additional 21.57~s of latency and 0.06~GB of peak memory.

\begin{table}[t]
\centering
\small
\setlength{\tabcolsep}{0pt}
\renewcommand{\arraystretch}{1.16}
\caption{Comparison of inference latency, peak allocated GPU memory, and OA on Houston 2013 using one NVIDIA RTX 4090 GPU. Results are averaged over 10 runs.}
\label{tab:complexity_analysis}
\begin{tabular}{@{}>{\raggedright\arraybackslash}m{.46\columnwidth}@{}|@{}>{\centering\arraybackslash}m{.19\columnwidth}@{}>{\centering\arraybackslash}m{.22\columnwidth}@{}>{\centering\arraybackslash}m{.12\columnwidth}@{}}
\hline
{\fontsize{8}{9.6}\bfseries\selectfont Method} & \mbox{\fontsize{8}{9.6}\bfseries\selectfont Latency (s)} & \mbox{\fontsize{8}{9.6}\bfseries\selectfont Memory (GB)} & \mbox{\fontsize{8}{9.6}\bfseries\selectfont OA (\%)} \\
\hline
GLA-CLIP~\cite{glaclip2026}~{\fontsize{6}{7.2}\selectfont\color{gray}CVPR\,2026} & 9.67 & 1.34 & 40.14 \\
SegEarth-OV~\cite{segearthov2025}~{\fontsize{6}{7.2}\selectfont\color{gray}CVPR\,2025} & 8.52 & 1.21 & 44.95 \\
SegEarth-OV3~\cite{segearthov3}~{\fontsize{6}{7.2}\selectfont\color{gray}arXiv\,2026} & 24.88 & 5.84 & 50.28 \\
HyperFree~\cite{hyperfree2025}~{\fontsize{6}{7.2}\selectfont\color{gray}CVPR\,2025} & 13.61 & 4.19 & 35.32 \\
SPECIAL ({\fontsize{7.5}{9}\selectfont PLG})~\cite{special2026}~{\fontsize{6}{7.2}\selectfont\color{gray}TGRS\,2026} & 28.37 & 1.33 & 55.57 \\
SPECIAL (full)~\cite{special2026}~{\fontsize{6}{7.2}\selectfont\color{gray}TGRS\,2026} & 289.22 & 2.01 & 46.70 \\
\rowcolor{black!10} \textbf{AMP (Ours)} & 49.94 & 1.39 & 71.34 \\
\hline
\end{tabular}
\vspace{-3pt}
\end{table}

\section{Conclusion}
\label{sec:conclusion}

In this paper, we present Associate, Match, and Propagate (AMP), a training-free framework that incorporates full-spectrum information into frozen VLMs for zero-shot hyperspectral image classification. AMP constructs class-agnostic spectral prototypes to model pixel--prototype and prototype--prototype associations. These associations modulate CLIP's visual attention, bringing spectral information into visual--text matching. AMP then refines the predictions through global prototype propagation and {local pixel propagation}. Experiments on 10 datasets spanning various scenes show that AMP improves performance over the previous methods, highlighting the value of full-spectrum guidance for zero-shot hyperspectral classification.
{
    \small
    \bibliographystyle{ieeenat_fullname}
    \bibliography{main}
}

\end{document}